\documentclass[runningheads]{llncs}

\usepackage[british]{babel}      
\usepackage{microtype}           
\usepackage{amsmath, amssymb}
\usepackage{graphicx}
\usepackage{booktabs}
\usepackage{multirow}
\usepackage{array}
\usepackage{xcolor}
\usepackage{float}
\usepackage{subcaption}
\usepackage{hyperref}
\usepackage{enumitem}
\usepackage{placeins}
\usepackage[T1]{fontenc}
\usepackage[compatibility=false]{caption}
\usepackage{comment}
\usepackage{textcomp}
\graphicspath{{images/}}

\newcommand{\ph}{\phantom{0}}
\newcommand{\vect}[1]{\mathbf{#1}}
\newcommand{\mat}[1]{\mathbf{#1}}
\newcommand{\norm}[1]{\left\|#1\right\|}
\newcommand{\Dmse}{D_{\mathrm{mse}}}

\newif\ifreviewversion
\reviewversionfalse   

\begin{document}
\pagestyle{empty}

\title{Joint Interpretability-Guided Pruning and Near-Optimal Weight Quantisation for Deep Vehicular Channel Estimators}

\titlerunning{Joint Pruning and Quantisation for Vehicular Channel Estimators}

\ifreviewversion
  \author{Anonymous submission}
  \authorrunning{Anonymous submission}
  \institute{Anonymised for double-blind review}
\else
  \author{
   Simbarashe A Ngorima\inst{1,2,3}\orcidID{0000-0002-0775-3529} \and
   Albert SJ Helberg\inst{1}\orcidID{0000-0001-6833-5163} \and
   Marelie H Davel\inst{1,2,3}\orcidID{0000-0003-3103-5858}
  }
  \authorrunning{SA Ngorima et al.}
  \institute{Faculty of Engineering, North-West University, South Africa
  \and Centre for Artificial Intelligence Research, South Africa
  \and National Institute for Theoretical and Computational Sciences, South Africa
  \email{aldringorima@gmail.com}\\
  \email{\{albert.helberg, marelie.davel\}@nwu.ac.za}\\
  }
\fi

\maketitle

\begin{abstract}
Deep learning based wireless channel estimators achieve strong performance but remain too large for deployment on resource constrained vehicular on-board units. Existing compression approaches for wireless estimators address structural pruning or weight quantisation in isolation, and the post-training quantisation (PTQ) methods used in this literature offer no theoretical guarantee on the resulting distortion. We present a joint compression pipeline combining interpretability-guided structured pruning with an adapted near-optimal vector quantiser (TurboQuant), demonstrated on the DPA-RDCNN IEEE 802.11p estimator. We show that the per-filter reconstruction error induced by vector quantisation satisfies a bound within a factor of 2.7 of the information-theoretic lower bound at any bit-width, and which applies by construction to any deep estimator using weight normalisation. Experiments across six vehicular channel models and five training seeds show that the joint pipeline preserves bit error rate at 4-bit over all pruning levels evaluated. At 2-bit, TurboQuant remains link-functional at compression ratios up to $86.2\times$, where both uniform PTQ baselines collapse to near-random output.

\end{abstract}

\section{Introduction}
\label{sec:introduction}

Channel estimation is the task of recovering how a wireless channel altered a transmitted signal. Its input is the received signal together with pilots, which are reference symbols whose transmitted values are known in advance. Its output is an estimate of the complex gain that the channel applied at each frequency and each point in time. The receiver uses this estimate to compensate for the distortion before decoding the data sent. Errors in the estimate propagate into those decisions, so an estimator is judged by the bit error rate (BER) of the recovered data rather than by the accuracy of the estimate alone.

Framed as a machine learning task, the estimator studied here maps one real-valued matrix, a coarse initial estimate of the channel across all frequencies and symbols in a transmission, to another matrix of the same shape that lies closer to the true channel. Training data is simulated, which makes the true channel available as a target. The task is structurally close to image denoising, with the two axes corresponding to frequency and time.

Reliable channel estimation is a prerequisite for coherent demodulation in vehicular networks, where high mobility and rapidly time-varying multipath channels simultaneously require high accuracy and low latency~\cite{gizzini2020deep}. Deep learning estimators have emerged as a compelling alternative to classical pilot-interpolation schemes~\cite{gizzini2021temporal}. In particular, the Data Pilot-Aided Residual Dilated Convolutional Neural Network (DPA-RDCNN)~\cite{ngorima_access2025}, which refines DPA-based channel estimates, has been shown to attain strong generalisation across six IEEE~802.11p channel models, including three not seen during training.

Deployment on vehicular on-board units (OBUs), the embedded radio modules fitted to vehicles, remains restricted because of resource constraints. The DPA-RDCNN used in~\cite{ngorima_access2025} occupies 25.94\,MB in 32-bit floating-point (FP32) precision. An OBU is built on an embedded platform rather than on the hardware used to train such a model. Its on-chip memory is measured in megabytes, and the estimator must share that memory with the rest of the protocol stack, so a model of this size exceeds the available budget before activations and intermediate buffers are accounted for~\cite{wang2024swapnet}. These OBUs also lack the hardware acceleration needed for complex deep learning architectures, further restricting deployment~\cite{alsaleh2025hybrid,mahmoudi2025toward}.

Joint pruning and quantisation pipelines are well established in the general deep neural network compression literature~\cite{han2016deep,gholami2022survey}. Within the wireless channel estimation literature, however, the two have been studied largely in isolation, and the post-training quantisation (PTQ) methods applied to wireless estimators carry no guarantee on the distortion they introduce. This matters in a safety-critical link, where a compressed estimator must behave predictably on propagation conditions that were not represented at calibration time. This paper addresses that gap by pairing interpretability-guided structured pruning with a weight quantiser that carries a provable distortion bound.

We make three main contributions:
\begin{itemize}
\item We adapt TurboQuant~\cite{turboquant2025} to the direction vectors of weight-normalised convolutional filters and show that, at any per-coordinate bit-width $b$, the resulting per-filter mean squared error (MSE) distortion $\Dmse$ satisfies $\Dmse \leq \frac{\sqrt{3}\,\pi}{2}\cdot 4^{-b}$. The unit-norm precondition holds by construction under weight normalisation, without distributional assumptions, which makes the guarantee applicable to any deep estimator using weight normalisation.
\item We develop a two-stage joint compression pipeline that combines structured interpretability-guided pruning with the adapted TurboQuant weight quantiser.
\item We demonstrate the pipeline on the DPA-RDCNN for various pruning levels and obtain results that surpass the existing state-of-the-art post-training quantisation techniques used for neural receivers. The proposed quantiser retains usable error rates at compression ratios where those methods fail, and, at 4-bit, does so with substantially lower variance across training runs.
\end{itemize}
The paper is organised as follows. Section~\ref{sec:related} reviews related work on deep channel estimation, on compression for wireless estimators, and on quantisers with distortion guarantees. Section~\ref{sec:system_model} describes the IEEE 802.11p system model. Section~\ref{sec:baseline_estimator} presents the baseline estimator, the deployment objective and the assumptions underlying the results. Section~\ref{sec:framework} presents the two-stage joint compression pipeline, including the adaptation of TurboQuant to convolutional filters. Section~\ref{sec:experiments} describes the experimental setup and the baselines. Section~\ref{sec:results} presents the results and limitations, and Section~\ref{sec:conclusion} concludes.

\section{Related Work}
\label{sec:related}
\subsection{Deep Learning for Vehicular Channel Estimation}
\label{sec:related_dl}
Channel estimation for IEEE 802.11p is made difficult by the combination of a long frame structure and rapid channel variation: each frame opens with a known preamble, and each subsequent symbol carries only four pilot subcarriers, so a receiver relying on the preamble alone suffers increasing error as the channel drifts from its state at the start of the frame. Classical interpolation schemes degrade quickly under mobility, and the more accurate variants require channel statistics rarely available at the receiver. Data-pilot-aided (DPA) schemes instead treat equalised and demapped data symbols as additional pilots for the following symbol, tracking the channel at low cost but remaining vulnerable to error propagation from incorrect early decisions.

Deep learning estimators have been proposed to suppress this error propagation. Gizzini~\textit{et al.}~\cite{gizzini2020deep} surveyed deep learning based estimation schemes for IEEE 802.11p and showed consistent gains over the classical baselines. These schemes span feedforward deep neural network (DNN) architectures, including a spectral temporal averaging DNN and an autoencoder-based DNN, each refining an initial classical channel estimate. The same group subsequently introduced a temporal averaging scheme based on long short-term memory networks~\cite{gizzini2021temporal}, which smooths the DPA estimate over the frame. The DPA-RDCNN of~\cite{ngorima_access2025} instead refines the full DPA estimate with a residual dilated convolutional network, described in Section~\ref{sec:baseline_estimator}.

\subsection{Compression of Wireless Estimators}
\label{sec:related_compression}
Work on reducing the cost of neural receivers has also targeted signalling overhead rather than network size. Mashhadi and G\"und\"uz~\cite{mashhadi2021pruning} learn a pilot design jointly with a downlink multiple-input multiple-output orthogonal frequency-division multiplexing (MIMO-OFDM) channel estimator, pruning the pilot set rather than the network weights. This reduces training overhead but leaves the estimator's memory footprint unchanged.

The second direction compresses the network itself. The Relevance-based Explanation and Architectural Complexity reduction for cHannel estimators (REACH) framework~\cite{ngorima_tvt2025} applies interpretability-guided structured pruning to the DPA-RDCNN for IEEE 802.11p OFDM channel estimation, significantly reducing the parameter count of the model while preserving baseline BER performance. On the quantisation side, Yellapragada~\textit{et al.}~\cite{yellapragada2025efficient} applied symmetric uniform PTQ to a neural OFDM receiver and showed that 8-bit per-channel PTQ can match the FP32 block error rate, which is the fraction of coded blocks that fail to decode, while 4-bit per-channel PTQ degrades it. 
\subsection{Quantisers with Distortion Guarantees}
None of the quantisation methods discussed above bound the error introduced during quantisation, and this gap persists even though joint pruning-and-quantisation pipelines are well established in the wider deep learning literature. Deep Compression~\cite{han2016deep} and the methods surveyed in~\cite{gholami2022survey} likewise provide no guarantee on the resulting distortion. A separate line of work does provide such a bound, stating in advance how far the reconstructed weights can deviate from the originals at a given bit-width.
 
A second limitation affects quantisers that do carry strong empirical performance. Most competitive post-training quantisers for large models, including activation-aware weight quantisation~\cite{lin2024awq}, are calibration-based, estimating an importance signal from a sample of representative inputs and allocating precision accordingly. That dependence is a liability when the deployed input distribution differs from the calibration distribution, which is precisely the situation for a vehicular estimator that must operate on propagation conditions outside its training set.
 
TurboQuant~\cite{turboquant2025} avoids both limitations. It is a data-oblivious vector quantiser for unit-norm vectors that achieves near-optimal MSE within a factor of $2.7$ of the rate-distortion lower bound, the smallest reconstruction error achievable by any quantiser at a given number of bits, by applying a random orthogonal rotation followed by coordinate-wise Lloyd-Max quantisation. Originally proposed for key-value cache compression in transformers, its theoretical guarantees have not previously been applied to wireless estimator weights.

\section{System Model}
\label{sec:system_model}
\subsection{Physical Layer and Channel Models}
The system follows the IEEE 802.11p physical layer. Data is transmitted using OFDM, which divides the available bandwidth into narrow frequency slices called subcarriers and sends a separate stream on each, most carrying data and a few carrying pilots. This is what makes channel estimation a two-dimensional problem, since the channel must be estimated for every subcarrier and every symbol. Bits are mapped using 16-point quadrature amplitude modulation (16QAM) and protected by a convolutional code. Table~\ref{tab:sim_params} lists the remaining physical layer parameters.

For a frame of $I = 50$ data symbols, DPA iteratively equalises and demaps the received symbols, using these soft decisions as additional pilots to produce an initial estimate $\hat{\vect{H}}^{\mathrm{DPA}} \in \mathbb{C}^{52 \times 50}$, with target $\vect{H} \in \mathbb{C}^{52 \times 50}$. Both are converted to real form in $\mathbb{R}^{52 \times 100}$ for network processing, by interleaving real and imaginary components along the symbol dimension.

We evaluate six vehicular channel models from the Acosta-Marum measurement campaign~\cite{acosta2007six}, a set of empirical models derived from field measurements of vehicle-to-vehicle links. Three are in-distribution (ID) channels used for both training and testing (VTV-SDWW, RTV-SS, VTV-EX) and three are out-of-distribution (OOD) channels used only for testing (VTV-UC, RTV-UC, RTV-EX). The OOD set assesses generalisation to unseen propagation conditions.
\begin{table}[ht!]
  \caption{IEEE 802.11p physical layer parameters.}
  \label{tab:sim_params}
  \centering
  \footnotesize
  \begin{tabular}{ll}
    \toprule
    Parameter & Value \\
    \midrule
    Carrier frequency & 5.9\,GHz \\
    Channel bandwidth & 10\,MHz \\
    FFT size & 64 \\
    Active subcarriers & 52 (48 data, 4 pilot) \\
    OFDM symbol duration & 8\,$\mu$s \\
    Cyclic prefix duration & 1.6\,$\mu$s \\
    Data symbols per frame, $I$ & 50 \\
    Modulation & 16QAM \\
    Channel coding & Convolutional, rate $\tfrac{1}{2}$, constraint length 7 \\
    Decoder & Soft-decision Viterbi \\
    \bottomrule
  \end{tabular}
\end{table}
\section{Baseline Estimator}
\label{sec:baseline_estimator}
The DPA-RDCNN takes the real-valued DPA estimate as input and produces a refined estimate of the same dimensions. It is a residual convolutional network in which successive blocks apply dilated convolutions along the subcarrier axis, so the receptive field grows geometrically with depth and the network can exploit correlation across widely separated subcarriers without the parameter cost of large kernels. Each block applies a convolution of width $K$ followed by a non-linearity, with a residual connection around the block, and a final projection layer maps back to the estimate dimensions. All convolutional layers use weight normalisation~\cite{salimans2016weight}. The baseline uses $K = 256$ filters per layer, giving $P = 6{,}484{,}580$ parameters and a FP32 footprint of 25.94\,MB.
 
Let $f_\theta : \mathbb{R}^{52 \times 100} \to \mathbb{R}^{52 \times 100}$ denote this estimator. The deployment objective is a compressed estimator $\hat f_{\hat\theta}$ whose storage satisfies the on-chip constraint of the OBU while preserving BER, that is
\begin{equation}
  \min_{\hat\theta} \ \mathrm{BER}(\hat f_{\hat\theta})
  \quad \text{subject to} \quad
  \|\hat\theta\|_{\mathrm{storage}} \leq S_{\max} .
  \label{eq:objective}
\end{equation}
We do not solve~\eqref{eq:objective} directly. The pipeline of Section~\ref{sec:framework} traverses a discrete set of feasible points indexed by the pruning width $K$ and the bit-width $b$, so Equation~\eqref{eq:objective} is the design target that motivates the choice of operating points rather than an optimisation carried out directly.

The results in this paper rest on three further assumptions. Perfect time and frequency synchronisation is assumed, so residual carrier frequency offset is not modelled. The channel is treated as constant over each symbol and allowed to change between symbols, the standard block-fading assumption at the mobility levels considered. Quantisation is applied to weights only, with activations remaining in FP32.

\section{Joint Compression Pipeline}
\label{sec:framework}
\begin{figure}[ht!]
\centering
\includegraphics[width=0.75\linewidth]{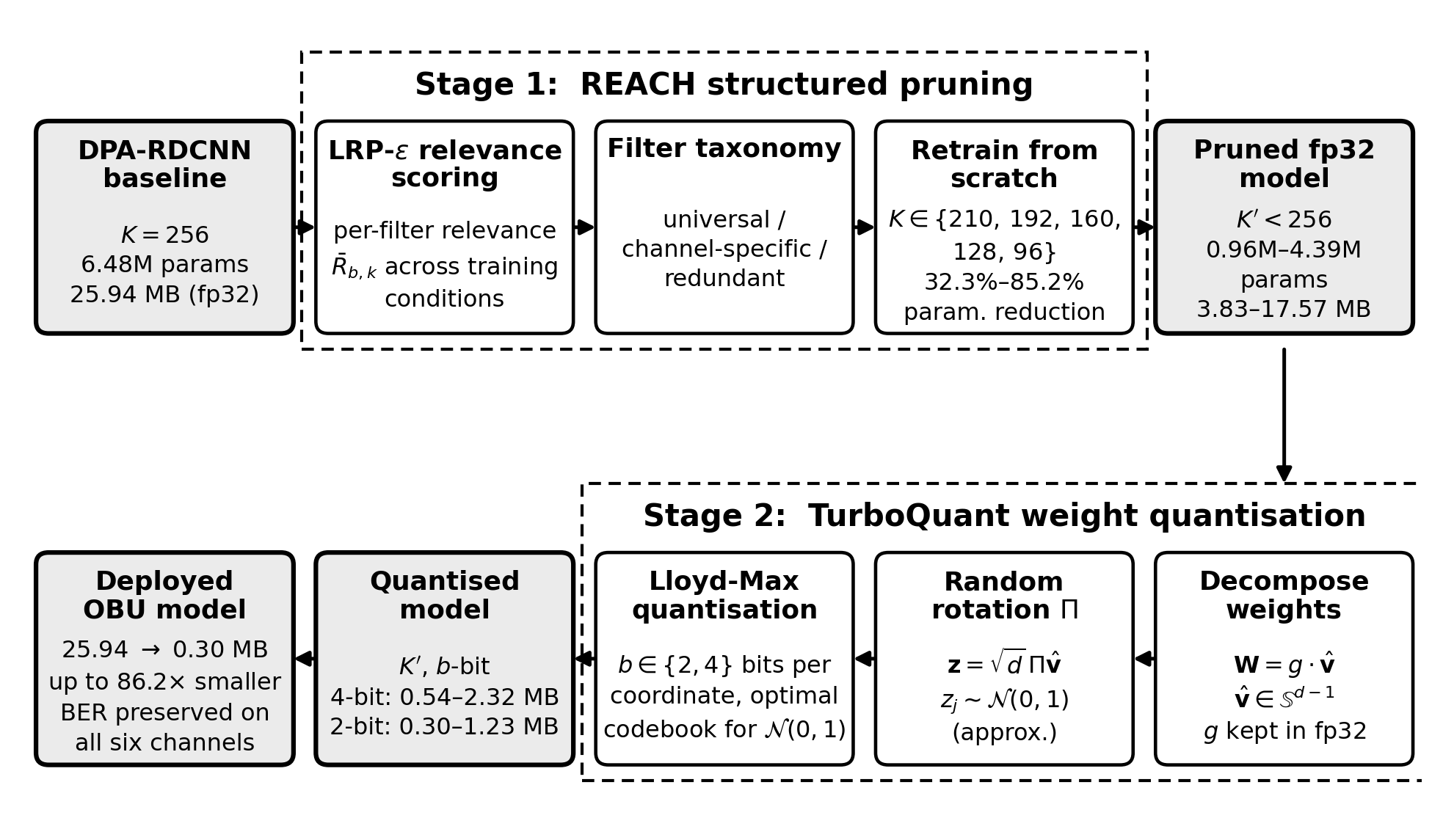}
\caption{Overview of the joint compression pipeline. Stage 1 applies LRP-$\varepsilon$ relevance scoring and structured pruning to reduce the baseline parameter count. Stage 2 applies TurboQuant weight quantisation to the unit-norm directional vectors of the pruned model, achieving up to $86\times$ overall compression.}
\label{fig:compression_pipeline}
\end{figure}

The pipeline compresses the DPA-RDCNN in two sequential stages, as shown in Fig.~\ref{fig:compression_pipeline}. Stage 1 applies REACH structured pruning to systematically reduce the parameter count of the FP32 baseline. Stage 2 applies TurboQuant weight quantisation to minimise the storage footprint of the deployed OBU model while preserving BER performance.

\subsection{Stage 1: REACH Structured Pruning}
We use the REACH framework of~\cite{ngorima_tvt2025} as a fixed pruning module to systematically reduce the parameter count of the FP32 baseline. REACH applies layer-wise relevance propagation (LRP)-$\varepsilon$~\cite{bach2015pixel} to compute per-filter relevance scores $\bar R_{b,k}$, where $b$ indexes the convolutional layer and $k$ indexes the filter within that layer. Relevance is accumulated across training conditions, so a filter that contributes strongly under one channel model but not others is distinguished from one that contributes uniformly. Filters are then classified as universal, channel-specific or redundant, the redundant filters are removed, and the narrower architecture is re-trained from scratch rather than fine-tuned. We prune the baseline width of $K = 256$ down to target widths $K \in \{210, 192, 160, 128, 96\}$, corresponding to parameter reductions ranging from 32.3\% to 85.2\%. Table~\ref{tab:pruning_levels} summarises the resulting compression points. Because each narrower architecture is re-trained from scratch, the role of the relevance analysis in this pipeline is to identify the widths $K$ at which the estimator retains its performance across both in-distribution and out-of-distribution channels.
%
\begin{table}[ht!]
  \caption{REACH pruning levels (from~\cite{ngorima_tvt2025}).}
  \label{tab:pruning_levels}
  \centering
  \footnotesize
  \begin{tabular}{cccc}
    \toprule
    $K$ & Parameters & Reduction (\%) & FP32 size (MB) \\
    \midrule
    256 (baseline) & 6{,}484{,}580 & 0.0  & 25.94 \\
    210            & 4{,}392{,}040 & 32.3 & 17.57 \\
    192            & 3{,}683{,}812 & 43.2 & 14.74 \\
    160            & 2{,}578{,}340 & 60.2 & 10.31 \\
    128            & 1{,}669{,}476 & 74.3 & \ph6.68 \\
    96             & \ph957{,}220 & 85.2 & \ph3.83 \\
    \bottomrule
  \end{tabular}
\end{table}
The DPA-RDCNN uses weight normalisation~\cite{salimans2016weight} on all convolutional layers, decomposing the effective weight as $\vect{W} = g\cdot\vect{v}/\|\vect{v}\|$, with $g\!\in\!\mathbb{R}_{>0}$ a scalar magnitude and $\vect{v}\!\in\!\mathbb{R}^{C_\mathrm{in}\cdot k}$ a direction vector, where $C_\mathrm{in}$ represents the number of input channels and $k$ denotes the spatial kernel size. The unit-norm direction $\hat{\vect v} = \vect{v}/\|\vect{v}\|$ lies on the hypersphere $\mathbb{S}^{C_\mathrm{in}\cdot k-1}$ by construction, a property exploited in Stage~2.
\subsection{Stage 2: Near-Optimal Weight Quantisation}
\paragraph{TurboQuant background.}
TurboQuant~\cite{turboquant2025} quantises a unit-norm vector $\vect{x} \in \mathbb{S}^{d-1}$ by applying a random orthogonal rotation $\mat{\Pi} \in \mathbb{R}^{d \times d}$ to produce $\vect{y} = \mat{\Pi}\vect{x}$, uniformly distributed on $\mathbb{S}^{d-1}$. By concentration of measure, each coordinate $y_j$ converges to $\mathcal{N}(0, 1/d)$ as $d \to \infty$, with distinct coordinates becoming asymptotically independent~\cite{vershynin2018high}. Each coordinate is then independently quantised using the optimal scalar quantiser for that distribution (Lloyd-Max~\cite{lloyd1982least,max1960quantizing}, precomputed once per bit-width). The following bound is established in~\cite{turboquant2025}.
\begin{theorem}[\cite{turboquant2025}]
\label{thm:turboquant}
For any bit-width $b\!\geq\!1$ and any unit-norm vector $\vect{x}\!\in\!\mathbb{S}^{d-1}$, the TurboQuant MSE quantiser satisfies
\begin{equation}
\Dmse\triangleq\mathbb{E}\!\left[\norm{\vect{x}-\hat{\vect{x}}}^2\right]
\leq \frac{\sqrt{3}\,\pi}{2}\cdot\frac{1}{4^b},
\label{eq:turboquant_bound}
\end{equation}
where $\hat{\vect{x}}$ denotes the quantised and reconstructed vector. This bound is within a factor $\sqrt{3}\,\pi/2\!\approx\!2.7$ of the lower bound $\Dmse\!\geq\!4^{-b}$.
\end{theorem}
\paragraph{Adaptation to convolutional filters.}
Weight normalisation during training makes Theorem~\ref{thm:turboquant} directly applicable to convolutional filters: each $\hat{\vect v}$ is unit-norm by construction, satisfying the mathematical precondition without requiring any distributional assumption. We quantise each $\hat{\vect v}$ at $b$ bits per coordinate and store the per-filter scalar magnitudes $g$ in FP32, which account for under $1\%$ of the parameter count at all pruning levels. After rotation, coordinates follow $\mathcal{N}(0,1/d)$ where $d{=}C_{\mathrm{in}}\cdot k$. We scale by $\sqrt{d}$ before quantisation against the standard-normal Lloyd-Max codebook and divide by $\sqrt{d}$ during reconstruction. The rotation matrix $\mat{\Pi}$ is generated deterministically per layer via orthogonal-triangular (QR) decomposition seeded from a hash of the layer name, and is exactly reproducible at inference time without storage overhead. 
We omit TurboQuant's optional quantised Johnson-Lindenstrauss stage~\cite{turboquant2025}, which makes inner-product estimates unbiased. That matters for softmax attention, whereas in convolution the error is governed by the total squared deviation, which the MSE-optimal stage already minimises.

\paragraph{Empirical validation of the bound.}
Table~\ref{tab:distortion} compares the measured distortion against the theoretical bounds of Equation \ref{eq:turboquant_bound}. 
Measured distortion is evaluated by computing the exact MSE between the FP32 direction vectors of the pruned DPA-RDCNN and their reconstructed counterparts across all layers. The measured values are consistent with Theorem~\ref{thm:turboquant} at all tested bit-widths, and all measured ratios remain well within the predicted $2.7\times$ gap.
\begin{table}[ht!]
  \caption{Empirical versus theoretical TurboQuant distortion ($K{=}210$, $d{=}840$).}
  \label{tab:distortion}
  \centering
  \footnotesize
  \begin{tabular}{ccccc}
    \toprule
    $b$ & Measured $\Dmse$ & Upper bound & Lower bound (lb) & Ratio to lb \\
    \midrule
    1 & 0.3632 & 0.6802 & 0.2500 & 1.45$\times$ \\
    2 & 0.1173 & 0.1700 & 0.0625 & 1.88$\times$ \\
    3 & 0.0345 & 0.0425 & 0.0156 & 2.21$\times$ \\
    4 & 0.0095 & 0.0106 & 0.0039 & 2.44$\times$ \\
    \bottomrule
  \end{tabular}
\end{table}

\section{Experimental Setup}
\label{sec:experiments}
This section describes how the data was generated, how the models were trained, how the compressed models are evaluated, and what they are compared against.

\subsection{Dataset}
Following the methodology in~\cite{ngorima_access2025}, the data is simulated using MATLAB to implement the complete IEEE 802.11p baseband transceiver chain and the Acosta-Marum vehicular channel models. Training data comprises 54{,}000 frames drawn from the three ID channels over a signal-to-noise ratio (SNR) range of 0--40\,dB in 5\,dB steps, split 75\%\,/\,25\% into training and validation partitions and stratified by SNR. Testing uses 2{,}000 frames per channel per SNR, generated independently of the training set and covering all six channel models over the same SNR range. The three OOD channels appear only in the test set, so performance on them measures generalisation to propagation conditions the model never saw.
 
All models share the DPA-RDCNN architecture described in Section~\ref{sec:baseline_estimator}. The unpruned baseline uses $K = 256$ filters per layer. Pruned variants at each target width $K \in \{210, 192, 160, 128, 96\}$ are obtained by applying REACH to the baseline and re-training the resulting narrower architecture from scratch on the training set, rather than fine-tuning the pruned weights.
 
Training is repeated with five random seeds at each width, so every mean and standard deviation in Section~\ref{sec:results} reflects variation across independent training runs. Quantisation adds no further stochasticity, since the rotation matrices are generated deterministically from the layer names.

\subsection{Quantisation}
Lloyd-Max codebooks for $\mathcal{N}(0,1)$ are precomputed once per bit-width and reused across all models. Link-level results are reported at $b \in \{2, 4\}$. 
The intermediate $b{=}3$ operating point behaves as expected between these two and is omitted for space, while Table~\ref{tab:distortion} validates the distortion bound across bit-widths. Following standard PTQ practice, quantised inference is simulated: each weight is quantised to $b$ bits, reconstructed to FP32 and written back into the model, and the forward pass runs unchanged in FP32. This isolates the error introduced by quantisation from any effect of integer arithmetic, and makes the compression ratios of Section~\ref{subsec:compression_ratios} storage figures.

\subsection{Evaluation Metrics}
We report two metrics: normalised mean squared error (NMSE), which measures how close the estimate is to the true channel, and BER, which measures how often the recovered bits are wrong. The two can diverge, as Section~\ref{sec:results} shows.
 
NMSE is the squared estimation error normalised by the energy of the true channel, averaged over the test frames and reported in decibels. Normalising by channel energy makes the measure comparable across channel models with different average gains, and a lower value is better. BER is the fraction of information bits recovered incorrectly, obtained by passing the channel estimates through the standard IEEE 802.11p receiver chain of equalisation, soft demapping, deinterleaving, Viterbi decoding and descrambling and comparing the recovered bits with those transmitted. BER is the decisive metric, since it measures what the receiver ultimately delivers. We report the mean and standard deviation of each metric across the five training seeds, at three SNR levels: 5\,dB, 20\,dB and 35\,dB. These characterise the channel-noise-dominated, conventional and quantisation-noise-dominated regimes respectively. Differences between methods are tested with Welch's two-sample $t$-test over the five seeds, which does not assume equal variances.

\subsection{Uniform PTQ Baselines}
\label{sec:baselines}
To isolate the contribution of near-optimal vector quantisation, we compare against two uniform PTQ baselines applied directly to the effective weight tensor $\vect{W}$. Both are symmetric and per-filter. Symmetric means the quantisation grid is centred on zero, so no offset is stored. Per-filter means a separate scale factor is computed for each output filter of a convolutional layer rather than one for the whole tensor, which allows filters with different weight ranges to use the full integer range. Deployment frameworks refer to this configuration as per-channel quantisation~\cite{tflite_quantization,onnx_quantization,pytorch_quantization}. We use per-filter throughout to avoid confusion with the wireless propagation channel.

Writing $W_{c,:}$ for the weights of filter $c$, both baselines compute a floating-point scale factor $s_c$ that maps the largest weight magnitude to retain, after any outlier clipping, onto the largest representable integer $q_{\max} = 2^{b-1} - 1$. Each weight is then rounded to the nearest multiple of $s_c$ within the range $[-s_c q_{\max},\, s_c q_{\max}]$. The two baselines differ only in how $s_c$ is chosen:

\begin{enumerate}
\item \textit{Absmax PTQ}: $s_c = \max_j |W_{c,j}| / q_{\max}$, so the scale is set by the single largest weight in the filter. This is the standard deployment default and the variant used in~\cite{yellapragada2025efficient}. 
\item \textit{Percentile PTQ}: $s_c$ is set from the 99.9th percentile of $|W_{c,:}|$ instead of its maximum, so that a small number of extreme weights do not stretch the grid for the rest. This is an outlier-robust variant, following the treatment of outliers in activation-aware weight quantisation~\cite{lin2024awq}.
\end{enumerate}

We apply both baselines to the same REACH-pruned models at identical bit-widths $b\!\in\!\{2,4\}$.
In all three methods, the final projection (head) and the residual-path projections (skip layers) are left in FP32, as is standard in PTQ: errors there reach the output without further averaging, and these layers hold only a small fraction of the parameters. The treatment is identical across methods and favours none of them.

\section{Results and Discussion}
\label{sec:results}
This section evaluates the joint compression pipeline. Section~\ref{subsec:nmse_surface} establishes the NMSE surface across pruning and noise levels. Sections~\ref{subsec:k210_comparison} and~\ref{subsec:k96_robustness} compare TurboQuant against the uniform PTQ baselines under mild and aggressive pruning. Section~\ref{subsec:compression_ratios} reports the resulting memory footprint and compression ratios, and Section~\ref{subsec:limitations} states the limitations.

\subsection{Joint Pipeline NMSE Surface}
\label{subsec:nmse_surface}
Table~\ref{tab:nmse_summary} reports NMSE for the joint pipeline at the mildest ($K{=}210$) and most aggressive ($K{=}96$) pruning levels at three SNR levels, with FP32 included as a reference. At 4-bit, the NMSE penalty relative to FP32 at 20\,dB SNR is roughly $2$--$3$\,dB across both pruning levels. At 2-bit, the penalty grows to approximately $13$\,dB, reflecting that TurboQuant is operating at the resolution limit imposed by Theorem~\ref{thm:turboquant} when only $2^2{=}4$ discrete values are available per coordinate.
\begin{table}[ht!]
  \caption{NMSE for the joint pipeline at $K{=}210$ and $K{=}96$, mean $\pm$ standard deviation (std) across five seeds, where TQ denotes TurboQuant. The FP32 row reports the unquantised pruned model as a reference.}
  \label{tab:nmse_summary}
  \centering
  \footnotesize
  \setlength{\tabcolsep}{4pt}
  \begin{tabular}{ccccc}
    \toprule
    \multirow{2}{*}{$K$} & \multirow{2}{*}{Bits} & \multicolumn{3}{c}{NMSE @ SNR level (dB)} \\
    \cmidrule(lr){3-5}
    & & 5\,dB & 20\,dB & 35\,dB \\
    \midrule
    \multirow{3}{*}{210} & FP32     & $-22.81 \pm 0.06$ & $-34.32 \pm 0.45$ & $-42.14 \pm 0.80$ \\
                         & 4-bit TQ & $-22.38 \pm 0.10$ & $-32.37 \pm 0.62$ & $-36.28 \pm 1.25$ \\
                         & 2-bit TQ & $-15.18 \pm 0.25$ & $-21.01 \pm 0.59$ & $-21.62 \pm 0.67$ \\
    \midrule
    \multirow{3}{*}{96}  & FP32     & $-22.33 \pm 0.06$ & $-32.43 \pm 0.18$ & $-39.90 \pm 0.32$ \\
                         & 4-bit TQ & $-21.54 \pm 0.09$ & $-29.29 \pm 0.46$ & $-31.94 \pm 1.05$ \\
                         & 2-bit TQ & $-15.20 \pm 0.98$ & $-18.63 \pm 1.28$ & $-19.06 \pm 1.32$ \\
    \bottomrule
  \end{tabular}
\end{table}

At 4-bit, BER tracks FP32 across all pruning levels despite the $2$--$3$\,dB NMSE penalty, since BER depends on QAM decision boundaries rather than absolute estimate accuracy. At 2-bit, the approximately $13$\,dB penalty causes BER to plateau at high SNR. Quantisation noise becomes the dominant source of error and channel-noise reduction can no longer reduce BER further.

\subsection{TurboQuant versus Uniform PTQ at \texorpdfstring{$K{=}210$}{K=210}}
\label{subsec:k210_comparison}

\begin{figure}[ht!]
  \centering
  \includegraphics[width=\linewidth]{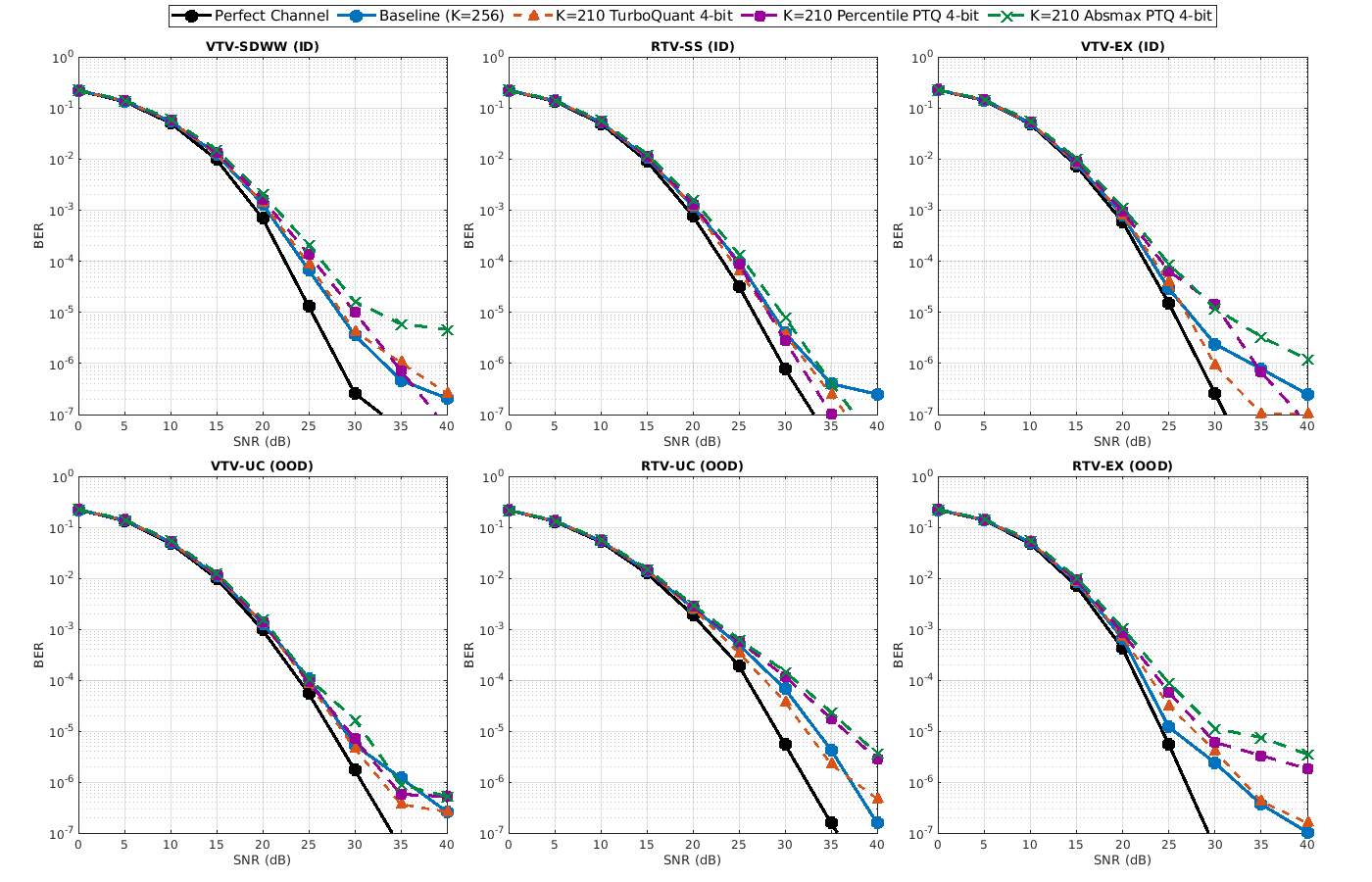}
  \caption{BER versus SNR at $K{=}210$, 4-bit, across all six IEEE~802.11p channel models. All three quantisation methods still decode reliably.}
  \label{fig:ber_b4_k210}
\end{figure}

\begin{figure}[ht!]
  \centering
  \includegraphics[width=\linewidth]{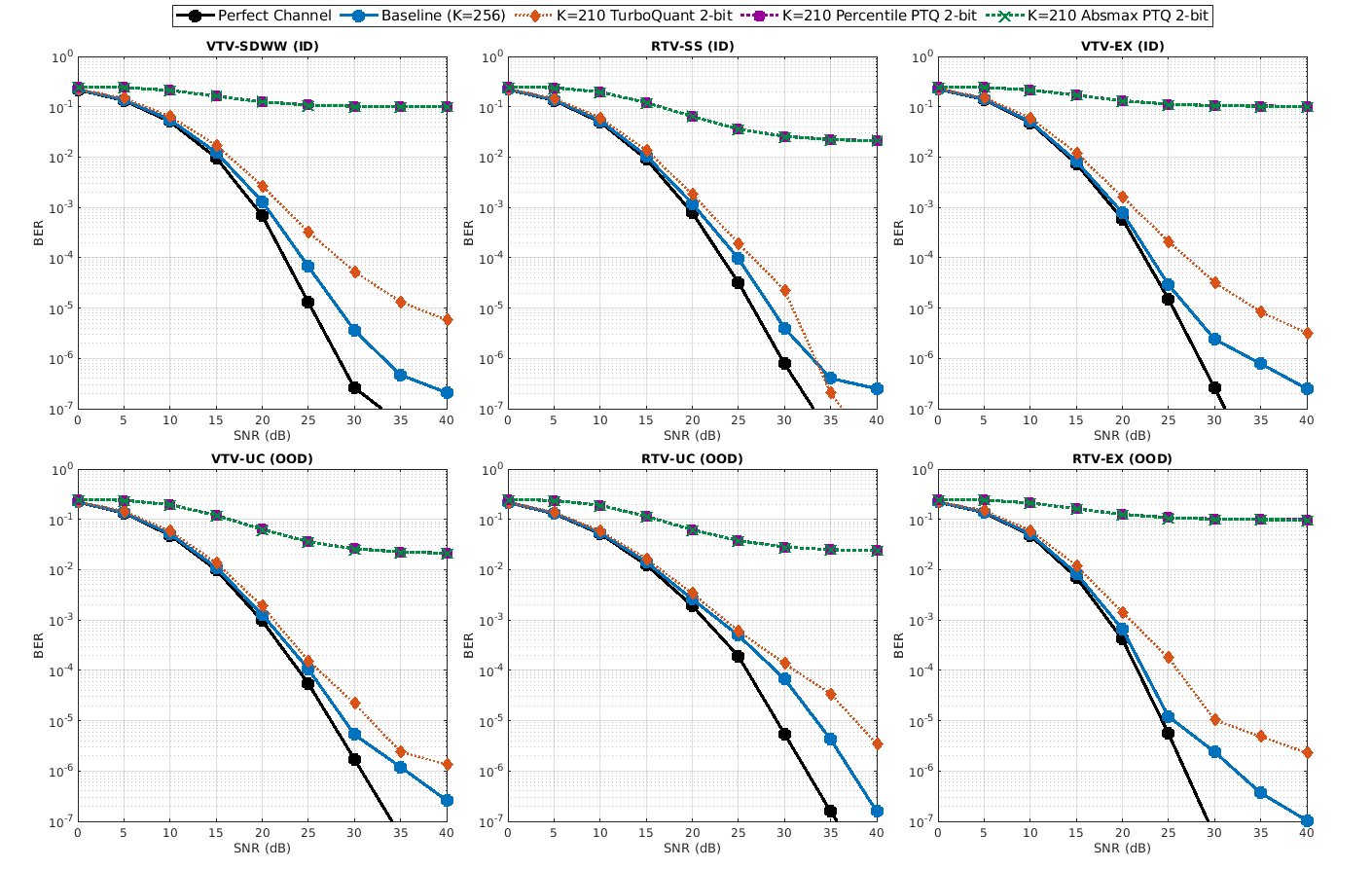}
  \caption{BER versus SNR at $K{=}210$, 2-bit. Both uniform PTQ variants collapse to near-random output across all SNRs and all channels.}
  \label{fig:ber_b2_k210}
\end{figure}

Fig.~\ref{fig:ber_b4_k210} (4-bit) and Fig.~\ref{fig:ber_b2_k210} (2-bit) compare the joint TurboQuant pipeline against the two uniform PTQ baselines at the mildest pruning level, $K{=}210$. Table~\ref{tab:nmse_k210k96} reports the corresponding seed-aggregated NMSE.
\paragraph{4-bit.}
At 4-bit, all three models still decode reliably, with BER curves that follow the shape of the FP32 baseline (Fig.~\ref{fig:ber_b4_k210}). TurboQuant is closest to the FP32 baseline on every channel, with percentile PTQ trailing narrowly. Absmax PTQ shows the largest deviation, with a visible BER plateau on VTV-SDWW above $30$\,dB. The differences are small enough that all three are deployable at 4-bit for $K{=}210$.

\paragraph{2-bit.}

At 2 bits per coordinate, each weight takes one of only four values (Fig.~\ref{fig:ber_b2_k210}). TurboQuant nonetheless retains a usable BER profile, tracking the FP32 baseline up to mid-range SNRs and continuing to improve with SNR thereafter. Both PTQ variants instead flatten at a BER between $10^{-2}$ and $10^{-1}$ on all six channels, regardless of SNR. The percentile and absmax curves overlap because at $b{=}2$, $q_{\max}{=}1$ and the integer codes are limited to $\{-1,0,+1\}$. This 2-bit collapse is a fundamental limit of uniform quantisation at $b{=}2$ on this class of models, not a failure of one specific scaling policy.

\paragraph{Quantitative gaps and SNR dependence.}
Table~\ref{tab:nmse_k210k96} quantifies the seed-aggregated comparison across all three SNR levels. At 4-bit, the TurboQuant advantage at $K{=}210$ grows from $+1.8$\,dB at 5\,dB SNR to $+12.0$\,dB at 35\,dB, and every gap significant at $p<0.01$. This consistent with the BER-NMSE decoupling discussed earlier: at low SNR channel noise dominates and the methods cluster, while at high SNR quantisation error becomes the limiting factor and the gap widens.

\paragraph{Predictability across seeds.}
At 4-bit, TurboQuant also exhibits lower seed-to-seed variance than the better PTQ baseline in every column of Table~\ref{tab:nmse_k210k96}, by a factor of roughly $2.5$ to $9$. At $K{=}210$, 20\,dB SNR, for example, the TurboQuant std is $0.62$\,dB against $2.66$\,dB for percentile PTQ. A quantiser whose output depends sensitively on the training seed is harder to validate for safety-critical deployment. At 2-bit the ordering reverses, because both PTQ variants collapse to the same near-random output on every seed, so their low variance there reflects consistent failure rather than reliability.

\begin{table}[ht!]
  \caption{NMSE (dB), mean\,$\pm$\,std over five seeds. TQ advantage is the gain over the better PTQ baseline, and all gains are significant at $p<0.01$ (Welch's $t$-test).}
  \label{tab:nmse_k210k96}
  \centering
  \scriptsize
  \setlength{\tabcolsep}{2.5pt}
  \begin{tabular}{l l cccccc}
    \toprule
    & & \multicolumn{3}{c}{4-bit} & \multicolumn{3}{c}{2-bit} \\
    \cmidrule(lr){3-5}\cmidrule(lr){6-8}
    $K$ & Method & 5\,dB & 20\,dB & 35\,dB & 5\,dB & 20\,dB & 35\,dB \\
    \midrule
    \multirow{4}{*}{210}
      & TurboQuant
        & $-22.4{\pm}0.1$ & $-32.4{\pm}0.6$ & $-36.3{\pm}1.3$
        & $-15.2{\pm}0.3$ & $-21.0{\pm}0.6$ & $-21.6{\pm}0.7$ \\
      & Percentile PTQ
        & $-20.6{\pm}0.5$ & $-23.5{\pm}2.7$ & $-24.3{\pm}3.1$
        & $\ph-4.5{\pm}0.1$ & $\ph-7.9{\pm}0.5$ & $\ph-8.2{\pm}0.6$ \\
      & Absmax PTQ
        & $-19.6{\pm}0.8$ & $-21.1{\pm}2.3$ & $-21.6{\pm}2.7$
        & $\ph-4.5{\pm}0.1$ & $\ph-8.0{\pm}0.5$ & $\ph-8.3{\pm}0.5$ \\
      & TQ advantage
        & $+1.8$ & $+8.9$ & $+12.0$
        & $+10.7$ & $+13.0$ & $+13.3$ \\
    \midrule
    \multirow{4}{*}{96}
      & TurboQuant
        & $-21.5{\pm}0.1$ & $-29.3{\pm}0.5$ & $-31.9{\pm}1.1$
        & $-15.2{\pm}1.0$ & $-18.6{\pm}1.3$ & $-19.1{\pm}1.3$ \\
      & Percentile PTQ
        & $-18.3{\pm}0.8$ & $-16.2{\pm}2.8$ & $-16.3{\pm}3.0$
        & $\ph-4.3{\pm}0.4$ & $\ph-9.7{\pm}0.6$ & $-10.5{\pm}0.8$ \\
      & Absmax PTQ
        & $-17.4{\pm}0.8$ & $-14.6{\pm}2.8$ & $-14.6{\pm}3.0$
        & $\ph-4.3{\pm}0.4$ & $\ph-9.6{\pm}0.7$ & $-10.4{\pm}0.9$ \\
      & TQ advantage
        & $+3.2$ & $+13.1$ & $+15.6$
        & $+10.9$ & $+8.9$ & $+8.6$ \\
    \bottomrule
  \end{tabular}
\end{table}
\subsection{Robustness Across Pruning Levels: \texorpdfstring{$K{=}96$}{K=96}}
\label{subsec:k96_robustness}

\begin{figure}[ht!]
  \centering
  \includegraphics[width=0.85\linewidth]{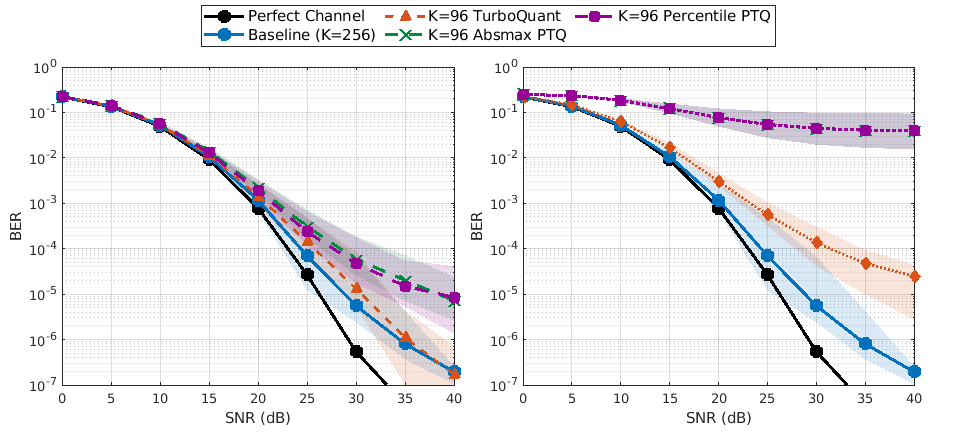}
  \caption{Geometric mean BER versus SNR at $K{=}96$ across all six IEEE~802.11p channel models. Shaded regions indicate the maximum and minimum BER performance spread across channels. Left: 4-bit. Right: 2-bit.}
  \label{fig:ber_agg_k96}
\end{figure}

We repeat the comparison at the most aggressive pruning level ($K{=}96$, $85.2\%$ parameter reduction). Fig.~\ref{fig:ber_agg_k96} shows the geometric mean BER, with shaded regions indicating the maximum and minimum BER spread across all six IEEE~802.11p channel models at 4-bit (left) and 2-bit (right).
\paragraph{4-bit.}
As at $K{=}210$ (Section~\ref{subsec:k210_comparison}), all three quantised methods track the FP32 baseline closely up to approximately $20$\,dB SNR (Fig.~\ref{fig:ber_agg_k96}, left). Beyond that, the two PTQ baselines continue to decrease with SNR but at a noticeably slower rate, ending roughly an order of magnitude above TurboQuant at 40\,dB. The NMSE gap to the better PTQ variant grows from $+3.2$\,dB at 5\,dB SNR to $+15.6$\,dB at 35\,dB (Table~\ref{tab:nmse_k210k96}).
\paragraph{2-bit.}
TurboQuant decreases monotonically with SNR (Fig.~\ref{fig:ber_agg_k96}, right), tracking the trend of the FP32 baseline at roughly an order of magnitude offset, and remains several orders of magnitude below the PTQ baselines on every channel. Both PTQ variants flatline at a geometric-mean BER of roughly $4\times10^{-2}$, as at $K{=}210$.

Table~\ref{tab:nmse_k210k96} shows that at 2-bit, PTQ NMSE barely changes between $K{=}210$ and $K{=}96$, while TurboQuant degrades from $-21.0$\,dB to $-18.6$\,dB at 20\,dB SNR. PTQ at 2-bit fails so completely that further pruning cannot worsen it, whereas TurboQuant has not yet reached that floor. This is also the only configuration where the TurboQuant advantage narrows as SNR rises, from $+10.9$\,dB to $+8.6$\,dB, indicating that the proposed quantiser is itself approaching the limit imposed by 2-bit encoding: mild pruning at 4-bit is tolerated by any of the uniform PTQ baselines, whereas aggressive pruning at 2-bit requires a near-optimal quantiser for the receiver to decode at all.

\subsection{Compression Ratios}
\label{subsec:compression_ratios}
Table~\ref{tab:compression} reports compressed model sizes and ratios. The mildest configuration ($K{=}210$, 4-bit) achieves $11.2\times$ compression with no measurable BER penalty, fitting within $2.32$\,MB, which renders it highly suitable for the strict on-chip memory limits of real-time vehicular baseband processors. At $K{=}96$ and 2-bit ($86.2\times$ compression to $0.30$\,MB), the proposed quantiser still decodes while both uniform PTQ variants do not.
\begin{table}[ht!]
  \caption{Compressed model size (MB) and ratio versus the $25.94$\,MB baseline.}
  \label{tab:compression}
  \centering
  \footnotesize
  \setlength{\tabcolsep}{5pt}
  \begin{tabular}{c r r r r r}
    \toprule
    \multirow{2}{*}{$K$} & \multirow{2}{*}{FP32} &
    \multicolumn{2}{c}{Quantised (MB)} &
    \multicolumn{2}{c}{Compression ratio} \\
    \cmidrule(lr){3-4}\cmidrule(lr){5-6}
     & (MB)  & 4-bit & 2-bit & 4-bit & 2-bit \\
    \midrule
    210 & 17.57 & 2.32 & 1.23 & 11.2$\times$ & 21.0$\times$ \\
    192 & 14.74 & 1.96 & 1.04 & 13.2$\times$ & 24.8$\times$ \\
    160 & 10.31 & 1.39 & 0.75 & 18.7$\times$ & 34.7$\times$ \\
    128 & \ph6.68 & 0.91 & 0.50 & 28.4$\times$ & 51.9$\times$ \\
    96  & \ph3.83 & 0.54 & 0.30 & 48.3$\times$ & 86.2$\times$ \\
    \bottomrule
  \end{tabular}
\end{table}
\subsection{Limitations}
\label{subsec:limitations}
The results cover one estimator architecture and six simulated IEEE 802.11p channel models, three of them unseen during training, so other standards remain untested, although the bound of Stage~2 holds for any weight-normalised network. Inference is simulated, so the compression ratios are storage figures rather than measured latency, and pruning is not ablated against magnitude or random criteria. 8-bit operation is omitted because uniform PTQ already matches FP32 there~\cite{yellapragada2025efficient}. What distinguishes this task from generic compression is that BER decouples from NMSE and the estimator must generalise to unseen propagation conditions, which favours a calibration-free quantiser with a distortion bound.

\section{Conclusion}
\label{sec:conclusion}
We combined REACH structured pruning with an adapted TurboQuant weight quantiser for the DPA-RDCNN vehicular channel estimator. The per-filter distortion of the quantisation stage is within $2.7\times$ of the information-theoretic lower bound and holds by construction for any weight-normalised estimator. Across five seeds, TurboQuant outperforms both uniform PTQ baselines in every configuration, with gains significant at $p<0.01$. At 4-bit all three methods decode, and TurboQuant's NMSE advantage grows with pruning and SNR to $+15.6$\,dB at $K{=}96$, alongside $2.5$--$9\times$ lower seed-to-seed variance. At 2-bit only TurboQuant decodes, down to $K{=}96$ at $86.2\times$ compression. Future work includes on-device integer inference on OBU hardware, ablations against magnitude and random pruning, further estimator architectures, and quantisation-aware fine-tuning.

\ifreviewversion
\else
\subsubsection{Acknowledgements}
This work is based on research supported in part by the National Research Foundation of South Africa (Grant Reference Number: RCDL240215206999) and by the Telkom Centres of Excellence programme.
Opinions expressed and conclusions arrived at are
those of the authors.
\fi

\bibliographystyle{splncs04}
\bibliography{ref}

\end{document}